\pdfoutput=1
\documentclass{style/primelab}

\usepackage{amsmath,amssymb}
\usepackage{xurl}
\usepackage{wrapfig}
\usepackage{needspace}
\hypersetup{
  pdftitle={Computed Torque Controls Any Chain Through Implicit Force-Sensorless Actuation Models},
  pdfauthor={Da Long, Zhiyang Dou, Peter Yichen Chen, Wojciech Matusik, Chao Liu},
  pdfkeywords={Machine learning for robot control, motion control, calibration and identification, robot modeling}
}

\newcommand{\best}[1]{#1}
\newcommand{\ff}{\mathrm{ff}}
\newcommand{\pmsd}[2]{#1\,$\pm$\,#2}
\newcommand{\gapbelowwrap}{\vadjust{\vskip 6pt}}
\newcommand{\tablenote}[1]{\par\vspace{3pt}{\footnotesize\color{metafg} #1\par}}

\title{Computed Torque Controls Any Chain\newline Through Implicit Force-Sensorless\newline Actuation Models}

\author[1]{Da Long}
\author[2]{Zhiyang Dou}
\author[1]{Peter Yichen Chen}
\author[2]{Wojciech Matusik}
\author[1]{Chao Liu}

\affiliation[1]{The University of British Columbia}
\affiliation[2]{Massachusetts Institute of Technology}

\abstract{
Computed torque control improves tracking by accounting for multibody
dynamics, yet most robots rely on position control because real transmissions, including gear
reductions, introduce backlash, vibration, and friction that break the
linear current-to-torque relation. Moreover, joint torque sensors add
cost, reduce joint stiffness, and are infeasible for complex mechanisms,
and many actuators expose only current or PWM inputs. We present a
self-supervised learning framework that bridges computed torques and
hardware commands without force/torque sensors. From closed-loop
motion logs, we infer effective joint torques via an explicit
dynamics model---even a simplified kinematic chain---and train an
implicit actuation model that maps these torques and state context to
raw actuator commands. We validate the framework across a
current-controlled serial arm (OMY-F3M), a low-cost
position-controlled arm (SO-101), and a low-cost coupled linkage hand (Amazing Hand). Deployed as feedforward with feedback, it reduces OMY-F3M tracking error by 61\% on held-out handwriting and 78--81\% at unseen speeds, while achieving 1.5--2.1\,mm RMS tracking error on SO-101 and 1\,mm on the linkage hand.
}

\correspondence{Chao Liu, \email{chao.liu@ubc.ca}}
\website{https://primerobots.org/project/control-anychain/}

\begin{document}
\maketitle

\section{Introduction}

\begin{wrapfigure}[17]{l}{0.40\textwidth}
  \centering
  \includegraphics[width=0.96\linewidth]{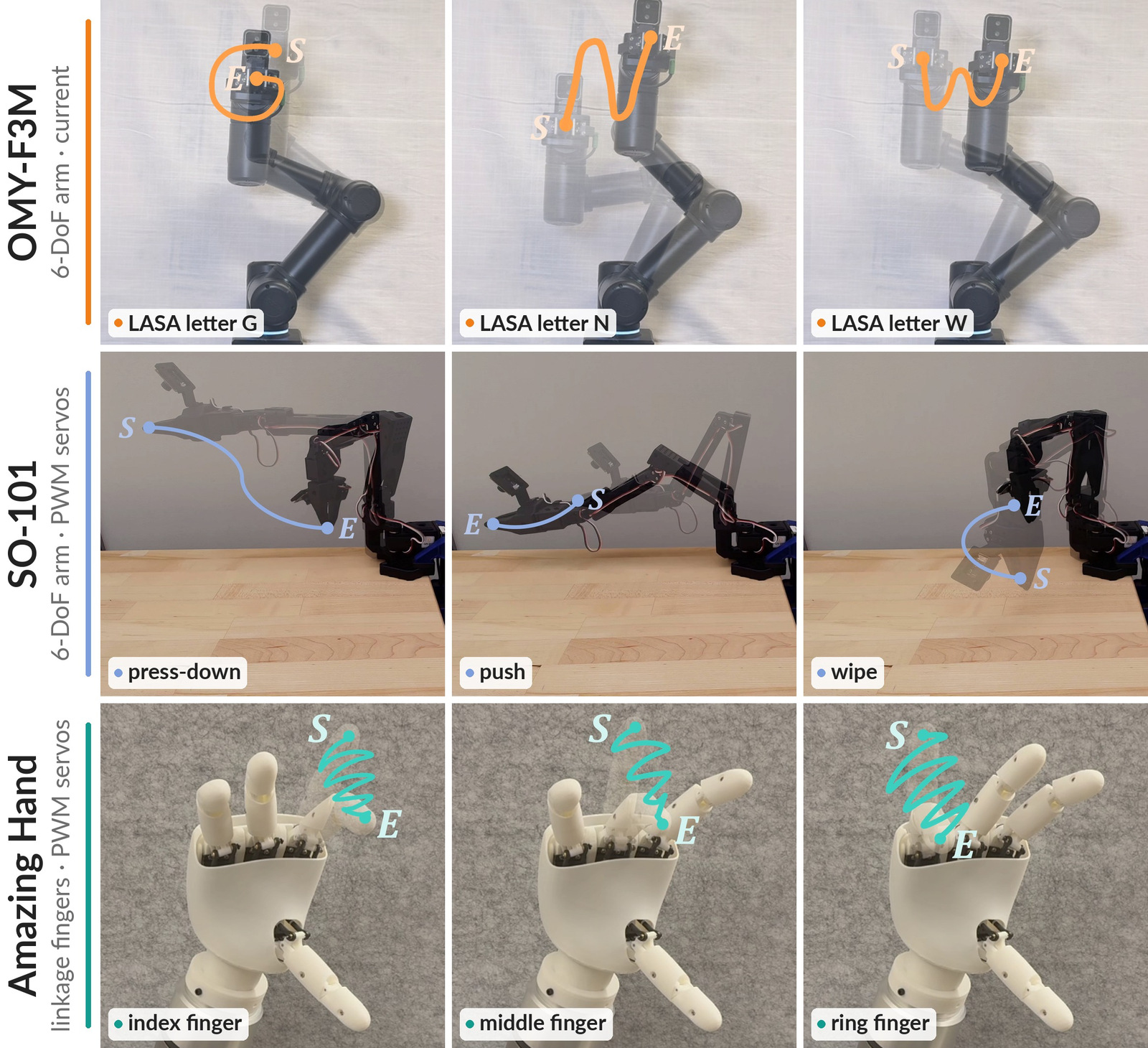}
  \caption{The three platforms, with test trajectories drawn on the robots (S: start, E: end).}
  \label{fig:setup}
\end{wrapfigure}

Position control dominates practical robots, yet it is inherently
reactive: corrective effort arises only after tracking errors
appear. During dynamic motions, uncompensated inertial, Coriolis, and
gravitational coupling causes tracking lag, speed sensitivity, and
reliance on high feedback gains that amplify noise and
resonance. Computed-torque control overcomes these limits by using a
rigid-body model to proactively predict the torque required by a
motion, leaving feedback to correct small residuals
\citep{siciliano2009robotics,an1988model,khosla1988experimental}. However,
it assumes that actuators faithfully deliver commanded torques. In
practice, geared drives introduce backlash, vibration, and nonlinear
friction \citep{armstrong1994survey}, especially at high gear ratios
where torque is no longer simply proportional to current. Current
sensing complicates drive electronics, while joint torque sensors add
cost, reduce stiffness, and are infeasible on compact or coupled
linkages (e.g. the Amazing Hand in Fig.~\ref{fig:setup}). Because many robots expose only current or pulse-width modulation (PWM) inputs, feedback with gravity compensation \citep{takegaki1981new} still leaves tracking lag. Translating model-computed torques into executable hardware commands thus remains a central challenge.

\begin{figure}[t]
  \centering
  \includegraphics[width=\textwidth]{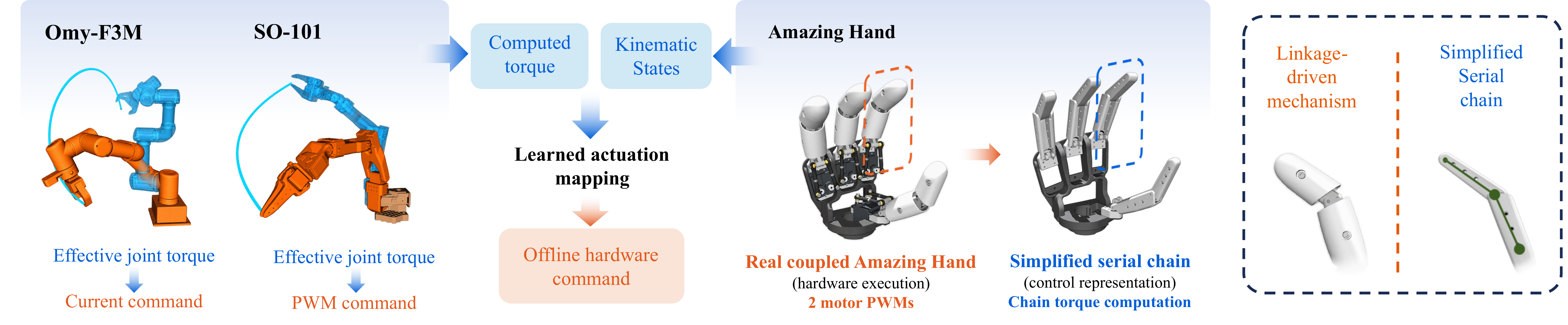}
  \caption{Overview. Effective joint torques are inferred from motion on a serial-chain dynamics model and mapped, together with kinematic state context, to raw actuator commands by a learned implicit actuation model: motor current on the OMY-F3M, and PWM duty cycle on the SO-101 and on the two servos of each Amazing Hand finger, whose linkage is represented by a simplified serial chain.}
  \label{fig:framework}
\end{figure}

Classical identification and supervised inverse-dynamics methods typically require dedicated excitation motions and torque labels from sensors or calibrated currents (Section~\ref{sec:related}). Recently, NeuralActuator \citep{dou2026neuralactuator} modeled servo actuation via differentiable simulation for a complementary objective: learning a forward dynamics and perception model that maps executed commands, state histories, and live effort telemetry to simulator torque surrogates and external forces (supervised with external force or payload labels). In contrast, computed-torque control requires the \emph{inverse} interface prior to execution---predicting the hardware command needed to realize a desired joint torque from motion logs alone, without force labels or live effort telemetry. Moreover, rather than assuming a one-to-one correspondence between modeled joints and actuators, we seek a unified control representation applicable to arbitrary serial-like kinematic chains.

We address this inverse actuation interface without force or torque
labels through a self-supervised learning framework for general
serial-like kinematic chains (Fig.~\ref{fig:framework}). Rather than
requiring an exact transmission model, we use an explicit serial-chain
dynamics model---including a simplified surrogate chain when the
physical mechanism involves closed-loop linkages---to assign a
consistent \emph{effective torque} to recorded motions. A lightweight
\emph{implicit actuation model} then maps these inferred effective
torques and a short window of kinematic states directly to hardware
commands, absorbing friction, backlash, motor dynamics, and
transmission coupling without identifying them separately. At
deployment, effective torques computed in joint space from a desired
motion provide proactive feedforward commands, while feedback
maintains motion execution against disturbances. Because the learned network is compact, the entire pipeline executes with minimal computational overhead and is well suited for real-time control. Our contributions
summarize the three core novelties of this work:
\begin{itemize}
  \item \emph{Self-supervised effective torque inference and lightweight actuation learning:} We infer effective joint torques from closed-loop motion logs via an explicit dynamics model and train a compact implicit torque-to-command interface suitable for real-time control without physical force/torque sensors or force labels;
  \item \emph{Generalizable control representation for arbitrary serial-like chains:} We show that simplified serial-chain models provide an effective control representation across both fully actuated chains and underactuated or coupled mechanisms where chain coordinates outnumber the actuators;
  \item \emph{Cross-platform validation including low-cost hardware:} We validate the
    framework on the current-controlled ROBOTIS OMY-F3M
    \citep{robotis2025omy} as well as two low-cost servo-driven platforms---the position-controlled SO-101 arm~\citep{therobotstudio2024soarm} and the coupled-linkage Amazing Hand
    \citep{pollen2025amazinghand}---across unseen shapes, speeds,
    waypoint regions, and untrained grasp postures.
\end{itemize}

\section{Related Work}
\label{sec:related}

\emph{Model-based control and identification.} Computed-torque control
\citep{siciliano2009robotics,an1988model,khosla1988experimental} and
gravity-compensated PD \citep{takegaki1981new} use analytical
rigid-body dynamics \citep{featherstone2008rigid} to decouple nonlinear
joint interactions and reduce tracking lag. Accurate deployment on
geared robots typically identifies inertial and friction parameters
from exciting trajectories and measured torques or calibrated currents
\citep{gautier1992exciting,swevers1997optimal,wensing2018linear,gaz2019dynamic,armstrong1994survey},
while extended friction models can be fitted to motion for servo
simulation~\citep{duclusaud2025extended}. Analytical dynamics of closed-loop mechanisms require loop-constraint Jacobians \citep{nakamura1989dynamics} and accurate link and friction parameters. In contrast, we learn the composite effective-torque-to-command relation without torque labels, enabling accurate trajectory tracking and generalizing across arbitrary serial-like kinematic chains via a simplified serial-chain representation.

\emph{Learning inverse dynamics and feedforward control.} Nonparametric regression \citep{vijayakumar2005incremental,nguyen2011model}, recurrent networks \citep{rueckert2017learning}, Deep Lagrangian Networks \citep{lutter2019deep}, and hybrid analytical--residual models \citep{nguyen2010using,callar2023hybrid} learn inverse dynamics from kinematic states, but rely on measured or current-derived torque targets on torque-controlled serial arms \citep{albu2007dlr}. Feedback-error learning and neural-network controllers \citep{kawato1987hierarchical,lewis1996multilayer} as well as iterative learning control \citep{bristow2006survey} adapt feedforward online or over repeated trials, whereas our implicit model is trained offline from closed-loop logs and transfers directly to unseen motions and speeds.

\emph{Actuator modeling and low-cost robot control.} Accessible servo-driven platforms widely adopted in robot manipulation \citep{zhao2023learning,cadene2024lerobot} rely primarily on position control because gear friction, backlash, and internal control loops obscure the torque-to-command relation. For simulation, forward actuator networks map commands and state histories to joint torques to aid sim-to-real transfer \citep{tan2018sim,hwangbo2019learning,masuda2023sim}, while NeuralActuator \citep{dou2026neuralactuator} learns a forward torque-surrogate and force-estimation model through differentiable simulation using pose trajectories and ground-truth force labels. Complementing these forward models, we construct the inverse actuation interface required for feedforward torque control, mapping desired effective torques directly to executable hardware commands across general kinematic chains.

\section{Method}

\subsection{General Torque Control Framework}
\label{sec:problem}
Consider a general serial-like kinematic chain with $n$ joints driven by $n_m$ actuators ($n_m \le n$), where $n_m=n$ corresponds to a fully actuated chain and $n_m<n$ corresponds to an underactuated or coupled mechanism. To unify control across both regimes, we distinguish the chain coordinates used for torque computation from the actuator coordinates used to command hardware. For $n_m$ actuators receiving commands $\boldsymbol{u}\in\mathbb{R}^{n_m}$ (current or PWM) every $\Delta t$ with measured actuator positions $\boldsymbol{m}\in\mathbb{R}^{n_m}$, the model serial chain has generalized coordinates $\boldsymbol{q}=\boldsymbol{\psi}(\boldsymbol{m})\in\mathbb{R}^{n}$ and rigid-body inverse dynamics
\begin{equation}
  \boldsymbol{\tau}=\mathrm{ID}(\boldsymbol{q},\dot{\boldsymbol{q}},\ddot{\boldsymbol{q}})
  =\boldsymbol{M}(\boldsymbol{q})\ddot{\boldsymbol{q}} + \boldsymbol{c}(\boldsymbol{q},\dot{\boldsymbol{q}})
  + \boldsymbol{g}(\boldsymbol{q}).
  \label{eq:rbd}
\end{equation}
For a fully actuated chain ($n_m=n$), $\boldsymbol{\psi}$ is the identity mapping. For an underactuated or coupled chain ($n_m<n$), $\boldsymbol{\psi}$ maps the $n_m$ actuator positions to the $n$ joint coordinates of a simplified surrogate serial chain (Section~\ref{sec:deployment}). By virtual work, the physical system obeys
\begin{equation}
  \boldsymbol{\Psi}(\boldsymbol{m})^{\!\top}\big(\boldsymbol{\tau}+\boldsymbol{\delta}\big)
  =\boldsymbol{a}(\boldsymbol{u},\boldsymbol{z}),
  \label{eq:real}
\end{equation}
where $\boldsymbol{\Psi}=\partial\boldsymbol{\psi}/\partial\boldsymbol{m}\in\mathbb{R}^{n\times n_m}$ is the transmission Jacobian, $\boldsymbol{a}(\boldsymbol{u},\boldsymbol{z})$ is the actuator generalized effort produced under command $\boldsymbol{u}$, and $\boldsymbol{\delta}$ collects effects omitted by \eqref{eq:rbd}, including friction, parameter errors, and unmodeled coupling forces. Here, $\boldsymbol{z}$ denotes unmeasured internal states such as friction regimes, backlash, PWM current dynamics, and servo filters. Because neither side of \eqref{eq:real} is measured without force or torque sensors, we treat $\boldsymbol{\tau}$ in \eqref{eq:rbd} as an \emph{effective torque} representation and learn the combined inverse mapping from effective chain torque and state context to $\boldsymbol{u}$.

\subsection{Self-Supervised Effective Torque Inference}
\label{sec:inversion}
Training requires an effective torque sequence for each recorded motion, inferred in a self-supervised manner from measured kinematics via the explicit dynamics model. We compare three reconstructions to test whether rollout consistency affects command prediction. Let $\boldsymbol{x}_k=(\boldsymbol{q}_k,\boldsymbol{v}_k)$ be the measured state with smoothed velocity $\boldsymbol{v}_k$, and $\boldsymbol{x}_{k+1}=\boldsymbol{\Phi}(\boldsymbol{x}_k,\boldsymbol{\tau}_k)$ the one-step transition of the simulated model under constant torque $\boldsymbol{\tau}_k$ (MuJoCo \citep{todorov2012mujoco}, six explicit Euler substeps).

\emph{Frame-wise inverse dynamics} (\textit{ID}) evaluates \eqref{eq:rbd} with central-difference acceleration:
\begin{equation}
  \boldsymbol{\tau}^{\mathit{ID}}_k=\mathrm{ID}\big(\boldsymbol{q}_k,\boldsymbol{v}_k,
  (\boldsymbol{v}_{k+1}-\boldsymbol{v}_{k-1})/(2\Delta t)\big).
  \label{eq:id}
\end{equation}
Its difference operator has gain $|\sin(\omega\Delta t)|/\Delta t$, which amplifies velocity noise with frequency $\omega$.

\emph{Per-step inversion} (\textit{PW}) fits each transition independently by damped Gauss--Newton initialized from \textit{ID}:
\begin{equation}
  \boldsymbol{\tau}^{\mathit{PW}}_k=\arg\min_{\boldsymbol{\tau}}
  \|\boldsymbol{\Phi}(\boldsymbol{x}_k,\boldsymbol{\tau})-\boldsymbol{x}_{k+1}\|^2_{\boldsymbol{W}},
  \label{eq:pw}
\end{equation}
with $\boldsymbol{W}=\mathrm{diag}(\boldsymbol{I},w_v\boldsymbol{I})$, enforcing single-step integrator consistency across consecutive noisy states.

\emph{Whole-trajectory inversion} (\textit{WT}) finds the torque sequence whose open-loop rollout from $\boldsymbol{x}_0$ reproduces the trajectory:
\begin{subequations}
  \label{eq:wt}
  \begin{align}
    \min_{\boldsymbol{\tau}_{0:T-1}}\quad &
      \sum_{k}\Big(\|\hat{\boldsymbol{q}}_k-\boldsymbol{q}_k\|^2
        + w_v\|\hat{\boldsymbol{v}}_k-\boldsymbol{v}_k\|^2
        + \lambda\|\boldsymbol{\tau}_k-\boldsymbol{\tau}_{k-1}\|^2\Big)
    \label{eq:wt_obj}\\
    \text{s.t.}\quad & \hat{\boldsymbol{x}}_{k+1}=\boldsymbol{\Phi}(\hat{\boldsymbol{x}}_k,\boldsymbol{\tau}_k),\qquad
      \hat{\boldsymbol{x}}_0=\boldsymbol{x}_0.
    \label{eq:wt_con}
  \end{align}
\end{subequations}
We solve \eqref{eq:wt} via Levenberg--Marquardt with Riccati steps and MJX Jacobians \citep{deepmind2023mjx}. To bound open-loop drift over long trajectories, we optimize overlapping temporal windows initialized from measured states and retain their central segments. While \textit{PW} and \textit{WT} incur higher offline cost than \textit{ID}, they require only a forward-simulatable model rather than an analytical inverse.

\subsection{Implicit Actuation Model}
\label{sec:model}
From closed-loop logs $\{\boldsymbol{m}_k,\boldsymbol{u}_k\}$ and inferred effective torques $\boldsymbol{\tau}_k$, we train an implicit actuation model $\boldsymbol{h}_\theta$ to predict $\boldsymbol{u}_k$. Because identical effective torques can require different commands across velocities, motion directions, or friction states, we invert \eqref{eq:real} by conditioning on a finite state window $\boldsymbol{s}_k=(\boldsymbol{m}_{k-P},\dot{\boldsymbol{m}}_{k-P},\dots,\boldsymbol{m}_{k+F},\dot{\boldsymbol{m}}_{k+F})$:
\begin{equation}
  \boldsymbol{u}=\boldsymbol{a}^{-1}\!\big(\boldsymbol{\Psi}^{\!\top}(\boldsymbol{\tau}+\boldsymbol{\delta}),
  \boldsymbol{z}\big)
  \approx \boldsymbol{h}_\theta(\boldsymbol{\tau}_k,\boldsymbol{s}_k).
  \label{eq:implicit}
\end{equation}
The window $\boldsymbol{s}_k$ approximates latent internal states $\boldsymbol{z}$ and configuration-dependent effects $\boldsymbol{\Psi}$. Future samples are included because feedforward is evaluated on a known desired trajectory; at deployment, future context comes from the reference trajectory rather than future measurements.

Drive physics motivates the structure of $\boldsymbol{h}_\theta$. For a current-controlled joint, $u\approx\tau/k_\tau+\delta(\cdot)/k_\tau$ with uncertain constant $k_\tau$. For a geared DC servo driven by PWM duty cycle $u$ from supply voltage $V_s$, the armature relation $V_s u=Ri+k_e N\dot q$ and torque balance $k_t N\eta_g\, i=\tau+\delta$ give
\begin{equation}
  u=\frac{R}{V_s k_t N\eta_g}\,(\tau+\delta)+\frac{k_e N}{V_s}\,\dot q,
  \label{eq:servo}
\end{equation}
with unknown resistance $R$, motor constants $k_t,k_e$, gear ratio $N$, and efficiency $\eta_g$. In both cases, the command is to first order affine in effective torque plus motion-dependent terms. We therefore decompose $\boldsymbol{h}_\theta$ as
\begin{equation}
  \boldsymbol{h}_\theta(\boldsymbol{\tau},\boldsymbol{s})=\boldsymbol{f}(\boldsymbol{\tau})
  +\Delta\boldsymbol{f}(\boldsymbol{\tau},\boldsymbol{s}),
  \label{eq:residual}
\end{equation}
where $\boldsymbol{f}(\boldsymbol{\tau})$ is the torque branch capturing the dominant torque-to-command relation, and $\Delta\boldsymbol{f}(\boldsymbol{\tau},\boldsymbol{s})$ is the state-dependent correction branch accounting for velocity, friction, and motion-history effects.

\subsection{Network Architecture and Training}
\label{sec:network}

\begin{wrapfigure}[12]{l}{0.48\textwidth}
  \centering
  \includegraphics[width=\linewidth]{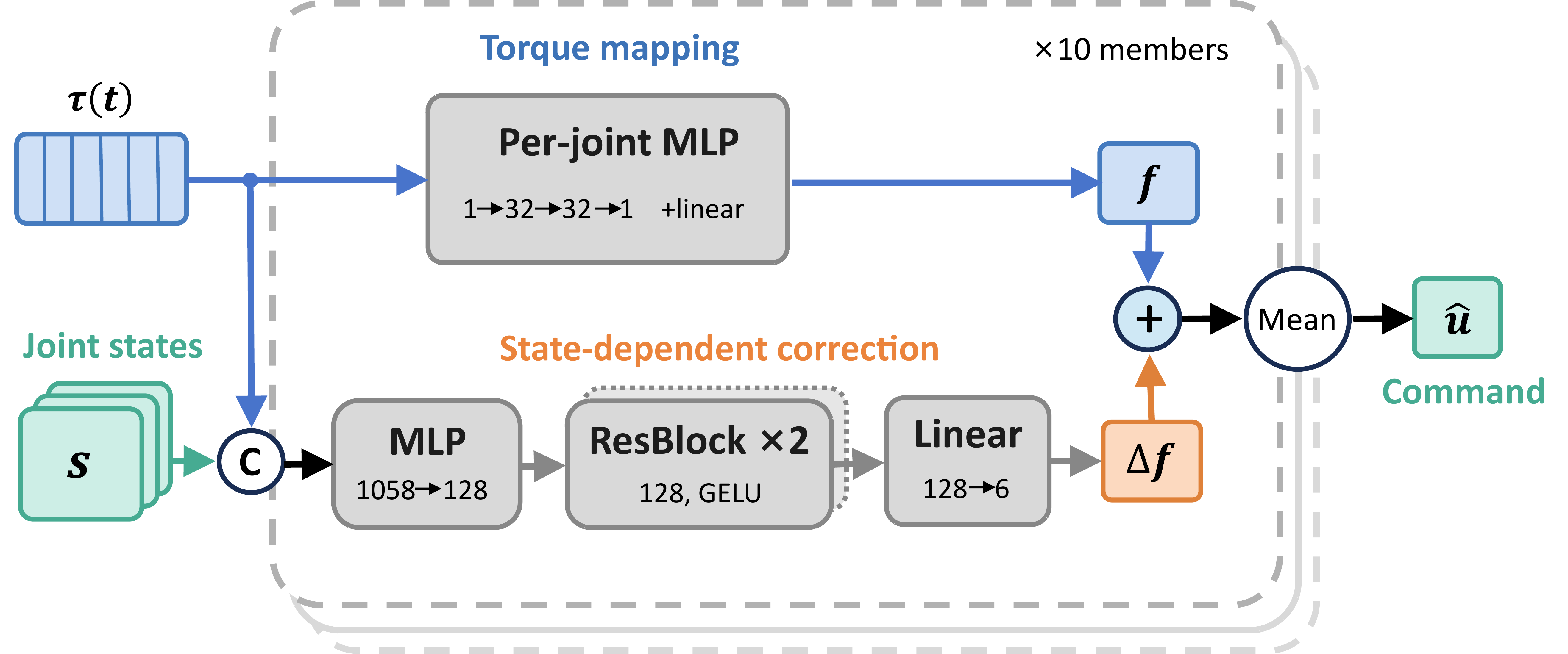}
  \caption{Implicit actuation model (layer sizes of the six-joint OMY-F3M); the command is the mean of ten networks.}
  \label{fig:network}
\end{wrapfigure}
The network implements both branches of \eqref{eq:residual} (Fig.~\ref{fig:network}). In $\boldsymbol{f}(\boldsymbol{\tau})$, when $n_m=n$, each joint's effective torque passes through an individual MLP ($1$--$32$--$32$--$1$) plus a linear cross-joint coupling layer representing \eqref{eq:servo}; when $n_m<n$, $\boldsymbol{f}$ is an MLP mapping the $n$ chain torques directly to the $n_m$ actuator channels. The correction $\Delta\boldsymbol{f}(\boldsymbol{\tau},\boldsymbol{s})$ passes $\boldsymbol{\tau}_k$ and the flattened window $\boldsymbol{s}_k$ (with boundary padding flags) through a linear layer, two width-128 residual blocks \citep{he2016deep} with GELU activations and dropout, and a zero-initialized output layer so that training starts from the torque branch alone. \gapbelowwrap With normalized inputs and targets, we minimize the standardized regression loss
\begin{equation}
  \mathcal{L}(\theta)=\frac{1}{N n_m}\sum_{k=1}^{N}\big\|\boldsymbol{\Sigma}_u^{-1}\big(
  \boldsymbol{h}_\theta(\boldsymbol{\tau}_k,\boldsymbol{s}_k)-\boldsymbol{u}_k\big)\big\|^2,
  \label{eq:loss}
\end{equation}
where $\boldsymbol{\Sigma}_u$ contains the training command standard deviations, using AdamW \citep{loshchilov2019decoupled} with exponential moving-average weights and validation selection. The deployed command is the ensemble mean of ten compact networks ($0.20$--$0.62$\,M parameters each) trained from different seeds \citep{lakshminarayanan2017simple}, enabling fast real-time inference.

\subsection{Unified Control Strategy and Deployment}
\label{sec:deployment}
\label{sec:linkage}

\begin{wrapfigure}[13]{l}{0.42\textwidth}
  \centering
  \includegraphics[width=0.98\linewidth]{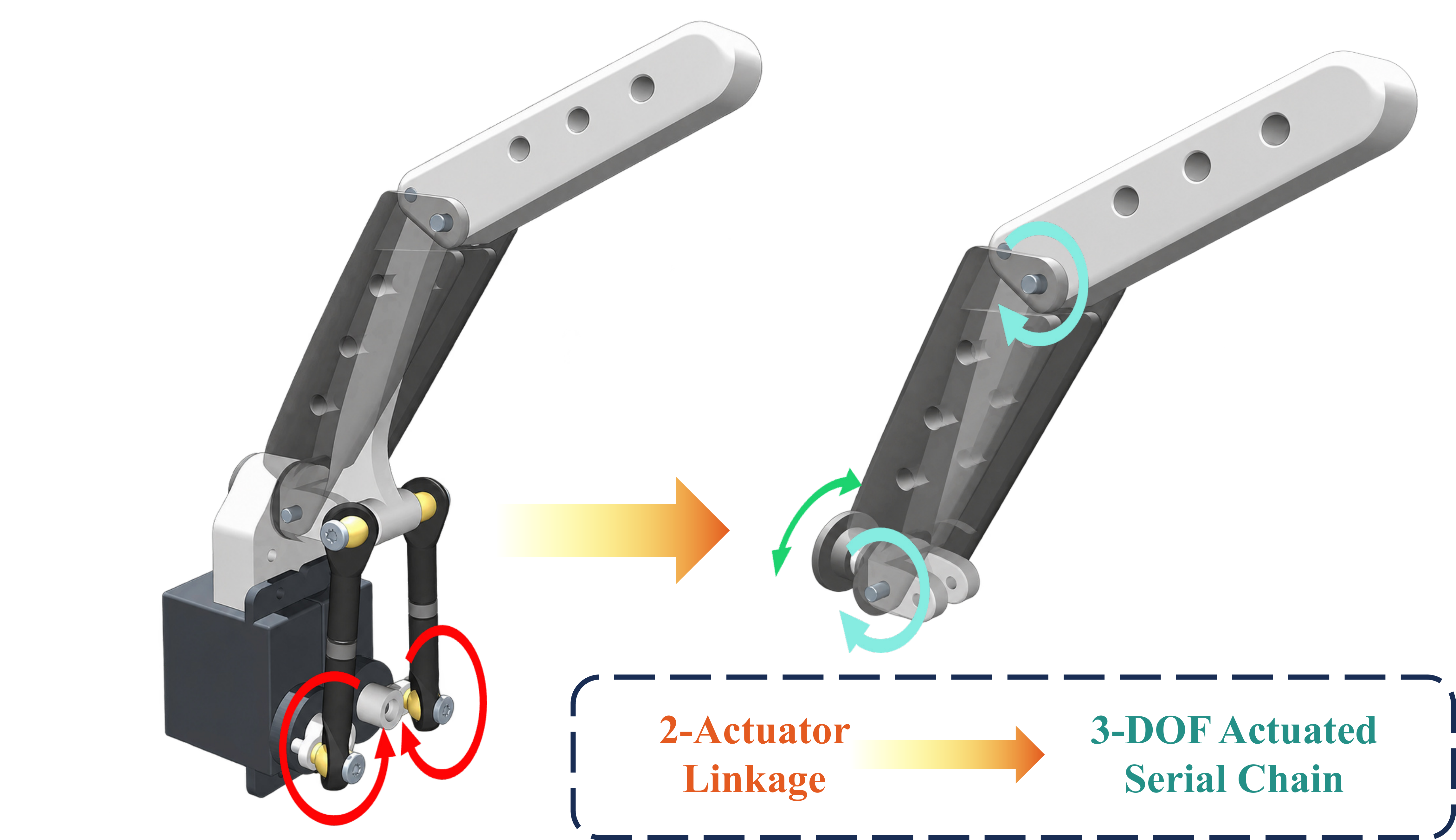}
  \caption{Amazing Hand finger: two servos drive a closed-chain linkage (left), represented by a
    three-hinge surrogate chain (right).}
  \label{fig:finger}
\end{wrapfigure}
Fully actuated chains ($n_m=n$) and underactuated or coupled mechanisms ($n_m<n$) share the exact same control strategy: the same explicit torque model \eqref{eq:rbd}, training setup \eqref{eq:loss}, and deployment pipeline. When a mechanism contains closed-loop linkages (such as the coupled finger in Fig.~\ref{fig:finger}), we avoid modeling internal linkage dynamics and loop constraints by pairing the known forward kinematics $\boldsymbol{q}=\boldsymbol{\psi}(\boldsymbol{m})$ with a simplified $n$-joint surrogate serial chain (Fig.~\ref{fig:finger}, right). The implicit actuation network maps the $n$ effective torques of this surrogate chain directly to the $n_m$ actuator commands, implicitly learning the transmission Jacobian $\boldsymbol{\Psi}(\boldsymbol{m})^{\!\top}$ and unmodeled coupling effects.

At deployment, for a desired trajectory, \gapbelowwrap the desired effective torque $\boldsymbol{\tau}_d$ is computed in joint space as in training (Section~\ref{sec:inversion}), combined with the desired state context $\boldsymbol{s}_d$, and mapped to the feedforward command $\boldsymbol{u}_\ff=\boldsymbol{h}_\theta(\boldsymbol{\tau}_d,\boldsymbol{s}_d)$. Because pure open-loop command replay cannot maintain motion execution on hardware under initial-state errors and disturbances, feedback is applied alongside $\boldsymbol{u}_\ff$ to sustain the motion and provide minor residual compensation. We quantify the relative feedforward contribution to the total command $\boldsymbol{u}$ by
\begin{equation}
  \eta = \frac{\sum_{k,j}|u_{\ff,kj}|}{\sum_{k,j}\big(|u_{\ff,kj}|+|u_{kj}-u_{\ff,kj}|\big)},
  \label{eq:share}
\end{equation}
summed over time steps $k$ and actuators $j$.

\section{Results}
\label{sec:results}
\label{sec:setup}

We evaluate our framework across three platforms spanning
current-controlled, low-cost servo-driven, and coupled linkage actuation (Fig.~\ref{fig:setup}), testing generalization across unseen shapes, speeds, waypoint regions, and untrained grasp postures.
(i) \emph{OMY-F3M} \citep{robotis2025omy} is a 6-DoF arm ($n_m=n=6$) with DYNAMIXEL-Y actuators in current mode at $200$\,Hz via \texttt{ros2\_control}; $\boldsymbol{u}$ is the nominal torque command in N$\cdot$m, converted to goal current by fixed drive constants whose nonlinearities our model compensates. Its data-collection baseline combines joint PD, gravity compensation, and, for handwriting, Coulomb friction feedforward; effective torques use the official MuJoCo model without friction and damping (windows $\boldsymbol{s}_k$ of $\pm 0.2$\,s for handwriting and $\pm 0.4$\,s for cosine).
(ii) \emph{SO-101} \citep{therobotstudio2024soarm} is a low-cost arm whose six serial-bus servos default to position mode; we use PWM mode (gripper fixed, $n_m=n=5$), logged at $250$\,Hz and at LeRobot's default $30$\,Hz~\citep{cadene2024lerobot}, with its published MuJoCo model and windows of $\pm 0.64$\,s and $\pm 1.27$\,s, respectively.
(iii) \emph{Amazing Hand}~\citep{pollen2025amazinghand} is a low-cost four-finger hand whose fingers each couple $n_m=2$ position-mode servos; we command PWM duty cycles in $\pm 1000$ at $80$\,Hz (logged under PD with velocity feedforward) through an $n=3$ surrogate chain (Fig.~\ref{fig:finger}) with windows of $\pm 1.0$--$1.5$\,s.
In \textit{PW} and \textit{WT}, $w_v=0.01$ and $\lambda=10^{-6}$ over overlapping windows of up to $4$\,s (arms) and $0.8$\,s (hand). Networks use dropout $0.3$, learning rate $10^{-3}$ (cosine decay), weight decay $10^{-2}$, and batch size $1024$; training takes at most $23$, $24$, and $35$\,min on NVIDIA RTX PRO 6000, RTX 5080, and RTX 3050 Laptop GPUs, with at most $1.9$\,GB peak memory. We report RMS and maximum end-effector (EE) errors on the arms, 3D fingertip errors on the hand, joint errors, and $\eta$ in \eqref{eq:share}, comparing our method (\textsf{Ours}) with the baseline controller on OMY-F3M (identical PD gains) and with built-in servo position control (\textsf{Pos.}) on SO-101 and Amazing Hand.

\subsection{Effective Torque Inference}
\label{sec:res_inversion}

\begin{wrapfigure}[17]{l}{0.47\textwidth}
  \centering
  \includegraphics[width=\linewidth]{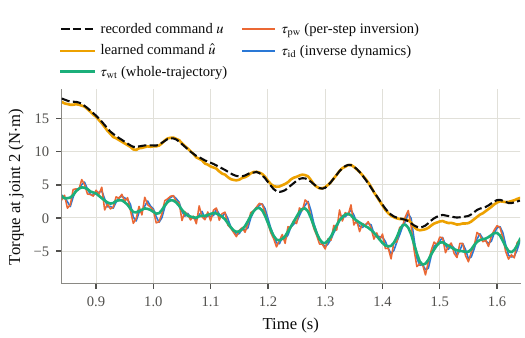}
  \caption{Effective model torque and command at OMY-F3M Joint 2 over $0.8$\,s of a held-out trajectory: recorded command $u$, the three inversions (\textit{ID}, \textit{PW}, \textit{WT}), and the learned command $\hat{u}$.}
  \label{fig:tau_zoom}
\end{wrapfigure}

To test whether rollout fidelity affects command learning, we compare \textit{ID}, \textit{PW}, and \textit{WT} on ten trajectories per platform (OMY-F3M handwriting, $50$\,Hz SO-101 logs, and index-finger cosine motions). While \textit{WT} achieves sub-$0.1$\,mm open-loop rollout accuracy where \textit{ID} and \textit{PW} drift, all three yield nearly identical command prediction: switching among them alters normalized validation RMS command error by at most $0.003$, within random-seed variation. Over $99\%$ of their difference lies above $5$\,Hz, which the state-conditioned network filters out. On OMY-F3M Joint 2 (Fig.~\ref{fig:tau_zoom}), inferred effective torques lie about $8$\,N$\cdot$m below the recorded command due to unmodeled drive losses, whereas our model predicts the command within $0.49$\,N$\cdot$m RMS. We use the best method per setup (\textit{ID} on OMY-F3M and $30$\,Hz SO-101, \textit{PW} on $250$\,Hz SO-101, and \textit{WT} on Amazing Hand).

\begin{figure}[t]
  \centering
  \includegraphics[width=\textwidth]{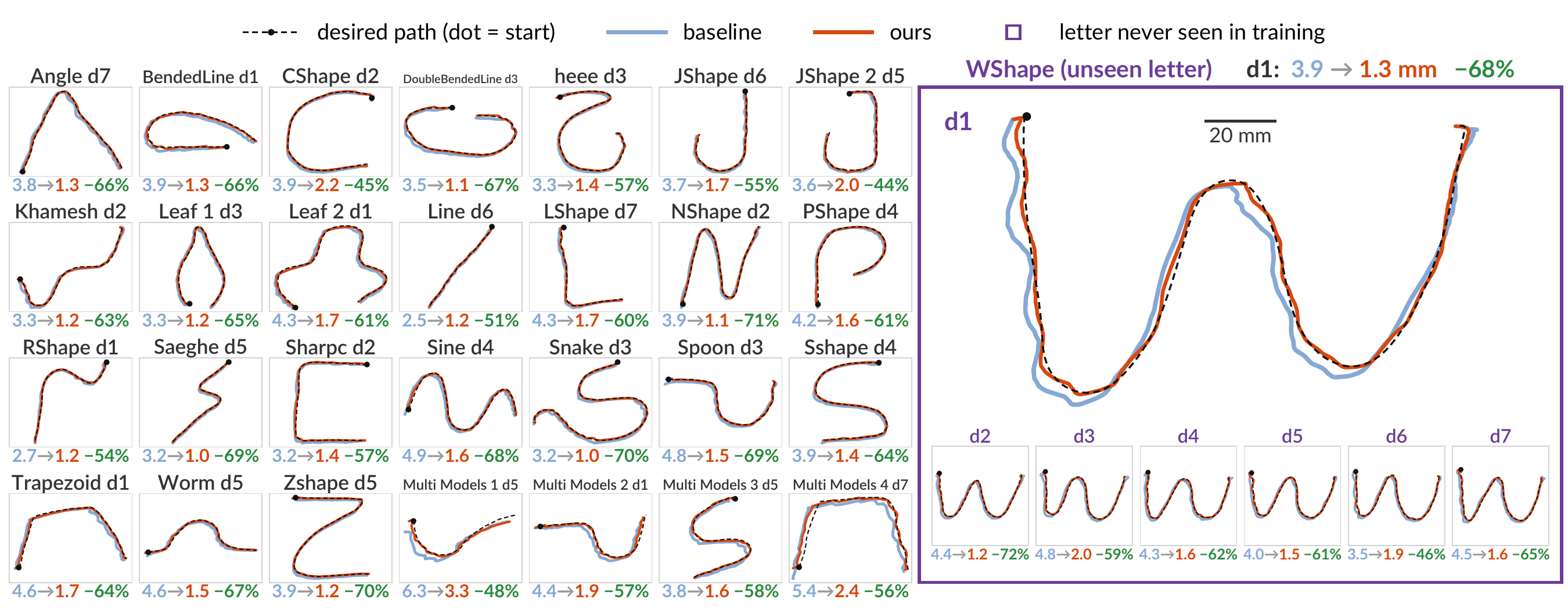}
  \caption{OMY-F3M tracking of the 35 held-out handwriting trajectories. Under each panel: end-effector RMS error [mm], baseline $\rightarrow$ ours, and the reduction. Framed: the letter W, never seen in training.}
  \label{fig:lasa}
\end{figure}

\begin{table}[t]
  \caption{Tracking Error and Feedforward Share on the 35 Handwriting Test Trajectories (OMY-F3M, Mean $\pm$ s.d.)}
  \label{tab:omy_lasa}
  \centering
  \footnotesize
  \renewcommand{\arraystretch}{1.15}
  \setlength{\tabcolsep}{1.5pt}
  \begin{tabular*}{\textwidth}{@{\extracolsep{\fill}}lccccccccc@{}}
    \toprule
    & \multicolumn{2}{c}{EE RMS error [mm]} & \multicolumn{2}{c}{EE max.\ error [mm]}
      & \multicolumn{2}{c}{Joint RMS error [mrad]} & \multicolumn{2}{c}{Joint max.\ error [mrad]} & $\eta$ [\%] \\
    \cmidrule(lr){2-3}\cmidrule(lr){4-5}\cmidrule(lr){6-7}\cmidrule(lr){8-9}\cmidrule(lr){10-10}
    Test set & Baseline & Ours & Baseline & Ours & Baseline & Ours & Baseline & Ours & Ours \\
    \midrule
    Seen letters (28)
      & \pmsd{3.95}{0.81} & \best{\pmsd{1.55}{0.49}} & \pmsd{7.31}{1.50} & \best{\pmsd{4.13}{1.07}}
      & \pmsd{6.7}{1.0} & \best{\pmsd{2.4}{0.7}} & \pmsd{23.0}{6.5} & \best{\pmsd{11.2}{3.1}} & \pmsd{84.5}{2.6} \\
    Unseen letter W (7)
      & \pmsd{4.21}{0.44} & \best{\pmsd{1.59}{0.28}} & \pmsd{7.68}{1.37} & \best{\pmsd{4.79}{0.82}}
      & \pmsd{6.6}{0.5} & \best{\pmsd{2.4}{0.3}} & \pmsd{23.3}{4.3} & \best{\pmsd{11.2}{2.5}} & \pmsd{85.8}{1.6} \\
    \bottomrule
  \end{tabular*}
  \tablenote{Baseline: the baseline controller used for data collection (gravity compensation, PD, and Coulomb friction feedforward). Ours: learned feedforward with the same PD gains. Joint errors over joints and time.}
\end{table}

\Needspace{24\baselineskip}
\subsection{OMY-F3M: Shape and Speed Generalization}

\begin{wrapfigure}[19]{l}{0.48\textwidth}
  \centering
  \includegraphics[width=0.98\linewidth]{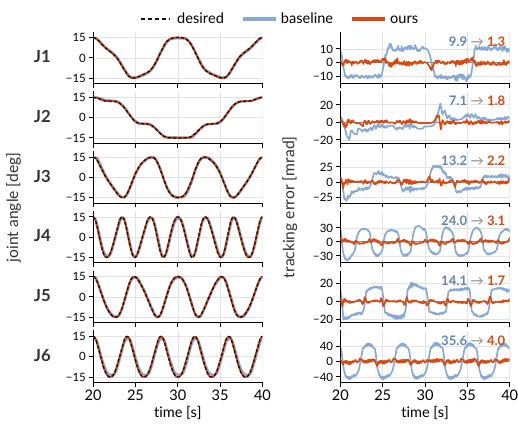}
  \caption{OMY-F3M tracking of a cosine test trajectory at nominal speed (middle $20$\,s of $60$\,s). Numbers: joint
    RMS error [mrad] over the trajectory, baseline $\rightarrow$ ours.}
  \label{fig:omy_cosine}
\end{wrapfigure}
\emph{Handwriting.} The 30 LASA shapes \citep{khansari2011learning} (seven demonstrations each), scaled into a $0.15$\,m vertical square, are written with joints 2--4 forward and backward at three speed scales (peak joint speeds $0.97$--$1.93$\,rad/s). Demonstrations of 28 shapes are split 5/1/1 for train/validation/test, while G is held out for validation and W for testing ($72$\,min of training data including brief random motions). On the 35 forward test trajectories at the slowest scale (Fig.~\ref{fig:lasa}, Table~\ref{tab:omy_lasa}), learned feedforward under identical PD gains reduces EE RMS error by $61\%$ on seen letters ($3.95\rightarrow1.55$\,mm) and by $62\%$ on the unseen W ($4.21\rightarrow1.59$\,mm), improving every trajectory with $\eta\approx 85\%$.

\emph{Speed generalization.} Six $60$\,s trajectories $q_i=A\cos(2\pi f_0c_it+\beta\sin(0.5\pi t))$ ($A=15^\circ$, $f_0=0.05$\,Hz, $\beta=0.2$, distinct permutations $\boldsymbol{c}$ of $(1,\dots,6)$) are trained at $0.8$--$1.2\times$ nominal speed and tested at $1.0\times$ (interpolation) \gapbelowwrap and $0.7\times, 1.3\times$ (extrapolation). Whereas the baseline shows sharp error reversals at velocity zero-crossings due to stiction (Fig.~\ref{fig:omy_cosine}), our state-conditioned model anticipates reversals, reducing EE RMS error by $78$--$81\%$ (from $9.6$--$10.1$\,mm to $1.83$, $1.91$, and $2.22$\,mm at $0.7\times$, $1.0\times$, and $1.3\times$; $\eta=83$--$85\%$).

\subsection{SO-101: Low-Cost Servo Actuation}

\begin{figure}[t]
  \begin{minipage}[t]{0.49\textwidth}
    \vspace{0pt}
    \centering
    \includegraphics[width=\linewidth]{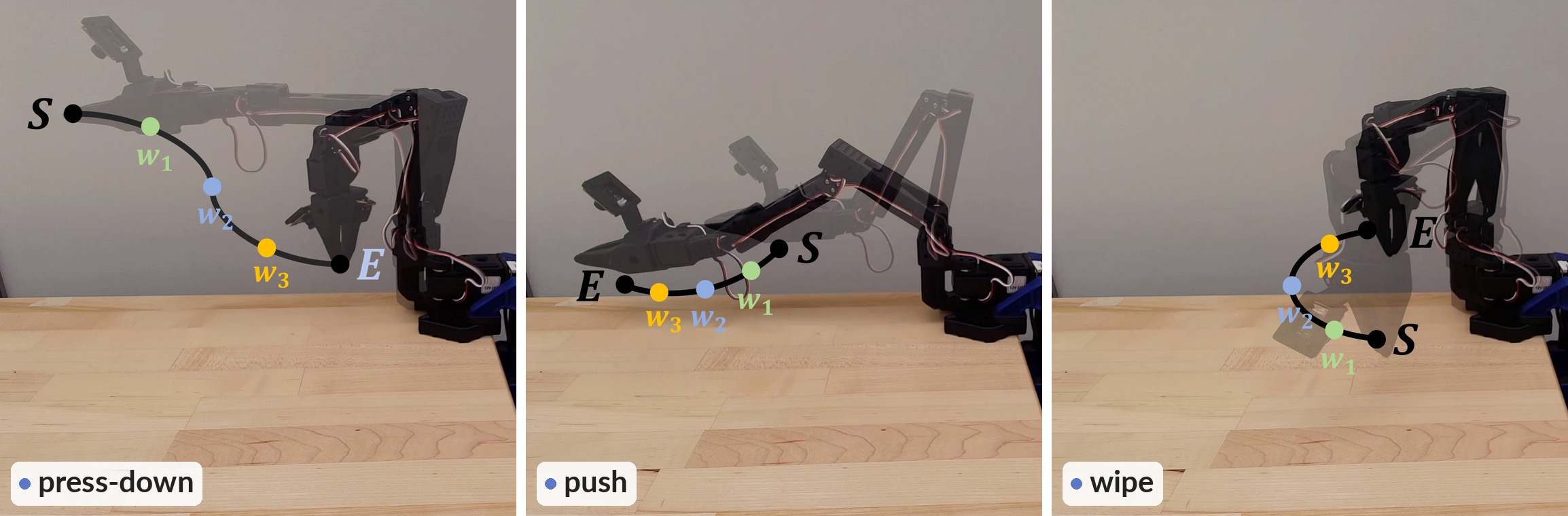}\\[3pt]
    \includegraphics[width=\linewidth]{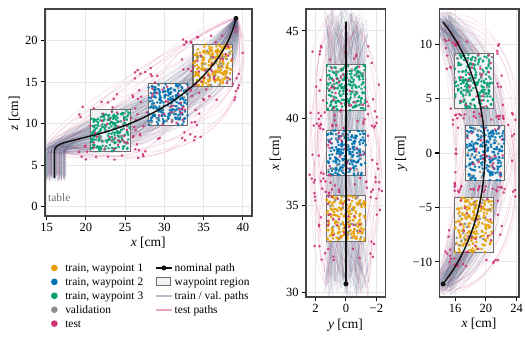}
    \caption{SO-101 motions. Top: press-down, push, and wipe on the real arm with nominal waypoints
      $w_1$--$w_3$. Bottom: waypoint distributions and gripper paths across splits.}
    \label{fig:so101_splits}
    \vspace{10pt}
    \includegraphics[width=\linewidth]{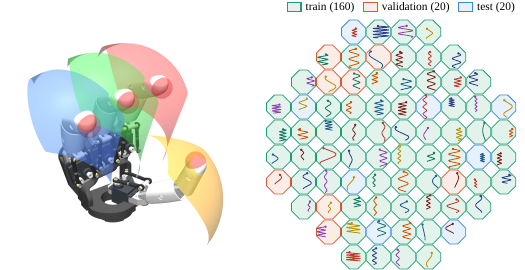}
    \caption{Amazing Hand data. Left: fingertip workspaces. Right: 76 of the 200 cosine trajectories in side--flex
      coordinates (dot: start), framed by split.}
    \label{fig:hand_reachable}
  \end{minipage}\hfill
  \begin{minipage}[t]{0.49\textwidth}
    \vspace{0pt}
    \footnotesize
    \captionof{table}{Tracking Error and Feedforward Share on the SO-101 Test Trajectories (Mean $\pm$ s.d.\ over Trajectories)}
    \label{tab:so101}
    \renewcommand{\arraystretch}{1.15}
    \setlength{\tabcolsep}{2pt}
    \begin{tabular*}{\columnwidth}{@{\extracolsep{\fill}}lccccc@{}}
\toprule
& \multicolumn{2}{c}{250\,Hz} & \multicolumn{3}{c}{30\,Hz} \\
\cmidrule(lr){2-3}\cmidrule(lr){4-6}
& EE RMS [mm] & $\eta$ [\%] & \multicolumn{2}{c}{EE RMS [mm]} & $\eta$ [\%] \\
\cmidrule(lr){2-2}\cmidrule(lr){3-3}\cmidrule(lr){4-5}\cmidrule(lr){6-6}
Motion & Ours & Ours & \textit{Pos.} & Ours & Ours \\
\midrule
Press-down & \pmsd{2.07}{0.12} & 65.9 & \pmsd{13.0}{1.8} & \pmsd{3.79}{0.73} & 74.4 \\
Push & \pmsd{2.05}{0.19} & 67.8 & \pmsd{23.4}{0.9} & \pmsd{3.22}{0.36} & 78.9 \\
Wipe & \pmsd{1.48}{0.33} & 61.8 & \pmsd{14.6}{1.6} & \pmsd{2.23}{0.49} & 79.1 \\
\bottomrule
\end{tabular*}

    \tablenote{In-region and out-of-region test trajectories combined: 60 per motion at 250\,Hz, 20 at 30\,Hz. Ours: learned feedforward with feedback. \textit{Pos.}: servo position control with LeRobot defaults.}
    \vspace{10pt}
    \captionof{table}{Finger Tracking on the 20 Test Cosine Trajectories (Mean over the Four Untrained Speeds)}
    \label{tab:hand_cos}
    \renewcommand{\arraystretch}{1.08}
    \setlength{\tabcolsep}{4pt}
    \begin{tabular*}{\columnwidth}{@{\extracolsep{\fill}}lccccc@{}}
\toprule
& \multicolumn{2}{c}{Tip RMS [mm]} & \multicolumn{2}{c}{Joint RMS [deg]} & $\eta$ \\
\cmidrule(lr){2-3}\cmidrule(lr){4-5}
Finger & \textit{Pos.} & Ours & \textit{Pos.} & Ours & [\%] \\
\midrule
Index & 2.00 & 0.99 & 0.90 & 0.41 & 74.8 \\
Middle & 1.82 & 0.87 & 0.82 & 0.36 & 74.3 \\
Ring & 1.79 & 0.94 & 0.81 & 0.39 & 75.8 \\
Thumb & 1.32 & 0.85 & 0.61 & 0.35 & 75.9 \\
\bottomrule
\end{tabular*}

    \tablenote{\textit{Pos.}: servo position control. Ours: learned feedforward with feedback.}
    \vspace{10pt}
    \captionof{table}{Reaching Accuracy on the 16 Grasps of the Real Hand (Learned Feedforward, Mean over Grasps)}
    \label{tab:hand_gesture}
    \setlength{\tabcolsep}{3pt}
    \begin{tabular*}{\columnwidth}{@{\extracolsep{\fill}}lcccc@{}}
\toprule
& \multicolumn{2}{c}{Final error} & Reach & \\
\cmidrule(lr){2-3}
Grasp group & Motor [deg] & Tip [mm] & RMS [deg] & $\eta$ [\%] \\
\midrule
Power, palm (5) & 0.55 & 0.39 & 0.77 & 71.9 \\
Power, pad (4) & 0.41 & 0.38 & 0.75 & 74.6 \\
Precision, pad (6) & 0.61 & 0.52 & 0.77 & 72.0 \\
Precision, side (1) & 0.48 & 0.39 & 0.74 & 73.4 \\
\midrule
All 16 grasps & 0.54 & 0.44 & 0.76 & 72.7 \\
\bottomrule
\end{tabular*}

    \tablenote{Final error: last second of the hold. Reach RMS: servo error during the reach.}
  \end{minipage}
\end{figure}

Press-down, push, and wipe are each varied 280 times by sampling three waypoints around nominal locations (Fig.~\ref{fig:so101_splits}): 200 for training, 20 for validation, and 20 in-region and 40 out-of-region test variants, the latter with every waypoint outside all training regions (Table~\ref{tab:so101}). At $250$\,Hz, learned feedforward tracks all 180 test trajectories within $1.48$--$2.07$\,mm EE RMS error ($4.2$--$4.8$\,mrad, $\eta=62$--$68\%$), with out-of-region errors within $0.06$\,mm of in-region ones. At LeRobot's default $30$\,Hz, it tracks 60 test trajectories within $2.23$--$3.79$\,mm ($5.0$--$5.8$\,mrad, $\eta=74$--$79\%$), nearly an order of magnitude below built-in servo position control ($13.0$--$23.4$\,mm, $27$--$43$\,mrad).

\subsection{Amazing Hand: Coupled Linkage Control}

\begin{figure}[t]
  \centering
  \includegraphics[width=\textwidth]{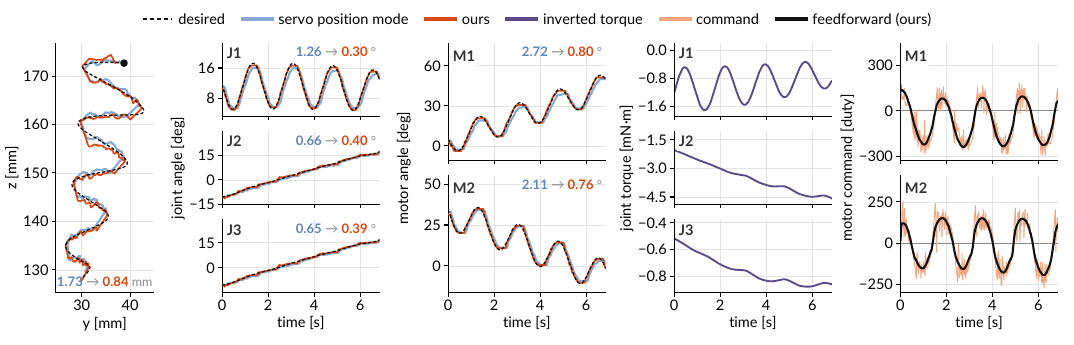}
  \caption{Index-finger tracking of an unseen cosine trajectory at the untrained speed 1.17$\times$. From left: fingertip path, joint angles of the simplified chain, motor angles, effective torque input of the network, and motor command with its feedforward part. Numbers: RMS error, servo position mode $\rightarrow$ ours.}
  \label{fig:hand_cos}
\end{figure}

\emph{Cosine trajectories.} Each fingertip moves on a 2D surface (Fig.~\ref{fig:hand_reachable}, left) parameterized by $\text{side}=(m_1+m_2)/2$ and $\text{flex}=(m_1-m_2)/2$. A bank of 200 trajectories (Fig.~\ref{fig:hand_reachable}, right) sweeps flex linearly while side follows $c+A\cos(2\pi nt+\varphi)$ within $|\text{flex}|,|\text{side}|\le 60^\circ$ and $|\text{flex}|+|\text{side}|\le 80^\circ$; it is split 160/20/20 and recorded at $0.67\times$, $1.0\times$ ($8$\,s), and $1.33\times$ nominal speed, and tests cover 20 unseen and 20 seen trajectories at seven speeds in $0.5$--$1.5\times$. Without an explicit linkage dynamics model, our controller tracks unseen trajectories at extrapolated speeds in fingertip, chain, and motor coordinates (Fig.~\ref{fig:hand_cos}). Over the 20 test trajectories at the four untrained speeds (Table~\ref{tab:hand_cos}), fingertip RMS error is $0.85$--$0.99$\,mm and joint RMS error $0.35$--$0.41^\circ$ ($\eta\approx 75\%$), better than servo position mode ($1.32$--$2.00$\,mm) and within $0.12$\,mm of training-speed accuracy.

\begin{figure}[t]
  \centering
  \includegraphics[width=\textwidth]{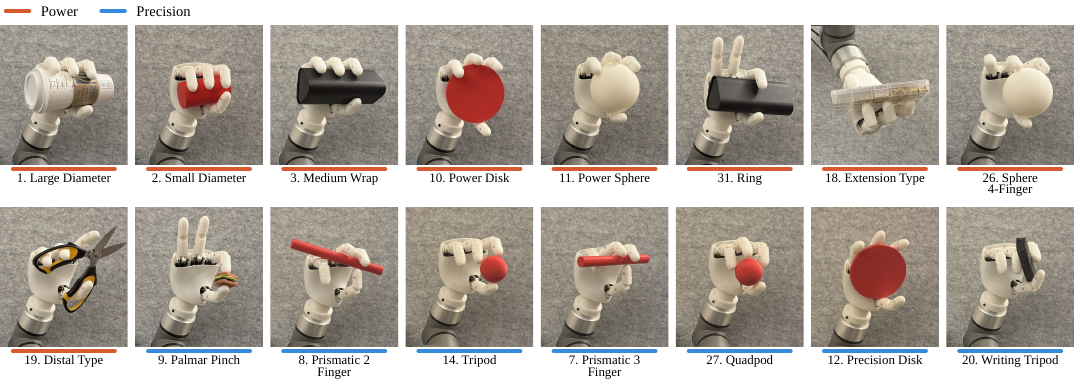}
  \caption{The 16 grasps of the GRASP taxonomy formed on the real Amazing Hand (bar: grasp type; number: taxonomy index).}
  \label{fig:hand_gesture}
\end{figure}

\emph{Grasp postures.} The 16 physically realizable grasps of the GRASP taxonomy \citep{feix2016grasp}, none seen in training, are reached from an open palm along a $2$\,s cosine profile and held for $2$\,s (three trials each), using models trained on the cosine bank plus 800 rest-to-rest moves (Fig.~\ref{fig:hand_gesture}). Moving all four fingers simultaneously, learned feedforward settles fingertips within $0.44$\,mm of target on average (final servo error $0.54^\circ$, reach RMS $0.76^\circ$, $\eta=72.7\%$; Table~\ref{tab:hand_gesture}), with similar accuracy when a finger leaves the cosine training octagon ($0.45$ vs.\ $0.43$\,mm).

\section{Conclusion}
This work presented a self-supervised learning framework that maps model-computed effective joint torques to raw hardware commands without force or torque sensors across arbitrary serial-like kinematic chains. Model-computed effective torques need not equal true physical actuator torques; rather, even when a coupled linkage is represented by a simplified surrogate chain whose coordinates outnumber the motors, explicit dynamics provide a consistent motion representation that a compact, state-conditioned implicit actuation network maps in real time to current or PWM commands. Conditioning on the state window $\boldsymbol{s}_k$ disambiguates velocity direction and friction history, while the dominance of low-frequency dynamics renders command learning insensitive to high-frequency differences among torque reconstructions. Trained offline from routine closed-loop logs without specialized excitation trajectories and deployed as feedforward with feedback compensation, the framework reduced OMY-F3M tracking error by $61\%$ on held-out handwriting and up to $81\%$ at unseen speeds, while achieving $1.5$--$2.1$\,mm tracking error on the low-cost SO-101 arm and sub-millimeter accuracy on the low-cost Amazing Hand.

Because training uses measured states containing physical execution jitter whereas deployment evaluates smooth desired reference states, a distribution shift arises that iterative retraining on executed motions could mitigate. Moreover, a finite state window captures only the regimes covered in training. Future work will include developing control strategies for adapting to new payloads, actuator thermal drift, or external contact.

\section*{Acknowledgment}
The authors used Gemini (Google) to polish the language of this manuscript and Claude (Anthropic) to assist with code development.

\bibliographystyle{plainnat}
\bibliography{references}

\end{document}